%% file: paper_template.tex
\documentclass[conference]{IEEEtran}
\usepackage{times}

\usepackage[numbers,sort]{natbib}
\usepackage{multicol}
\usepackage{amsmath,amssymb}
\usepackage{graphicx}
\usepackage{booktabs}
\usepackage[font=footnotesize]{caption}
\usepackage[table]{xcolor}
\definecolor{tablegray}{HTML}{ECECEC}
\definecolor{robogray}{HTML}{52514e}
\definecolor{nemesisgreen}{HTML}{4a7500}
\usepackage[bookmarks=true,hidelinks]{hyperref}

\graphicspath{{figures/}}

\hypersetup{
  pdfauthor={Cunjun Yu, Yuyao Liu, Anxing Xiao, Yiqing Xu, David Hsu},
  pdftitle={RoboNemesis: Active Testing of Agentic Robotics}
}

\begin{document}

\title{RoboNemesis: Active Testing of \\
Agentic Robotics}

\author{
    Cunjun Yu$^{1}$,
    Yuyao Liu$^{1}$,
    Anxing Xiao$^{1}$,
    Yiqing Xu$^{2}$,
    David Hsu$^{1}$\\
    $^{1}$NVIDIA Research \qquad
    $^{2}$Stanford University
}
\maketitle

\input{sections/0_abstract}

\IEEEpeerreviewmaketitle

\input{sections/1_introduction}
\input{sections/2_related_work}
\input{sections/3_formulation}
\input{sections/4_method}
\input{sections/5_experiments}
\input{sections/6_plan}

\input{sections/7_conclusion}

\bibliographystyle{plainnat}
\bibliography{references}

\end{document}

%% file: sections/0_abstract.tex
\begin{abstract}
Robotic benchmarks evaluate policies by their success rate on fixed test instances, yet coding agents writing robot programs are rapidly saturating these benchmarks. Once saturated, a benchmark can neither rank programs nor provide useful feedback for improvement. Reaching a 100\% success rate, however, does not mean a task is solved, because no fixed test set can cover every valid instance of the task. Instead, different coding agents may overfit to the sampled instances by exploiting different hidden physical assumptions. We therefore hypothesize that harder \textit{passive} benchmarks of the same task quickly re-saturate, whereas an \textit{active} benchmark adapting to each program more effectively overcomes saturation. To test this, we present RoboNemesis, an active testing system with two components. First, to expose hidden assumptions, a coding agent inspects a fixed program and its rollouts, builds valid instances where the program fails, and explains each failure (the \textit{nemesis}). Second, to ensure every failing instance is solvable, an independent solver checks that a solution exists (the \textit{validator}). A validated failure \textit{breaks} the program, allowing RoboNemesis to compare programs by how often and how quickly they break and to test whether failures transfer across programs. In preliminary experiments on LIBERO-Plus and KinDER, RoboNemesis breaks most programs with a 100\% success rate, showing that failures rarely transfer across programs and stem from recurring physical assumptions of the coding agent.
For more details, see our \href{https://research.nvidia.com/labs/agentic-robot-intelligence-lab/projects/robneme/}{\textcolor{nemesisgreen}{project~page}}.
\end{abstract}

%% file: sections/1_introduction.tex
\section{Introduction}
\label{sec:introduction}

\suppressfloats[t]
\begin{figure}[t]
  \centering
  \includegraphics[width=\columnwidth]{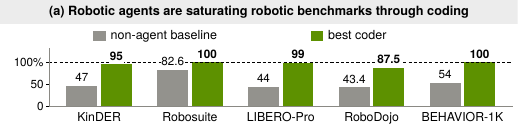}\\[5pt]
  \includegraphics[width=\columnwidth]{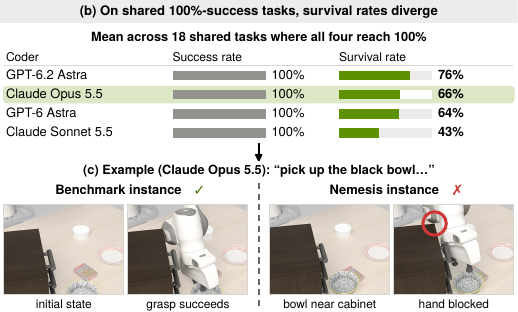}
  \caption{\textbf{Saturated success rates hide failures.} \textbf{(a)} Reported
  success rates for a non-agent baseline and the best coding agent on each
  benchmark~\cite{merler2026agentic,lu2026aspire,robodojoLeaderboard2026,wang2026roboduo}.
  The comparison covers seven Robosuite tasks and two BEHAVIOR-1K tasks.
  \textbf{(b)} Across 18 shared tasks where all four coders reach 100\% success
  on passive tests, mean survival rates (share of five attack runs with no validated
  failure) still span 43--76\%. \textbf{(c)} On a LIBERO-Plus task (``pick up
  the black bowl next to the cookie box and place it on the plate''), Claude
  Opus~5.5's program always grasps the bowl's base-facing rim.
  }
  \label{fig:teaser}
\end{figure}

Benchmarks provide a standardized way to evaluate and compare robot policies,
and a high success rate remains the main evidence that a method works. Recently,
however, coding agents that write robot policies as
programs~\cite{liang2022cap,merler2026agentic} have begun saturating robotics
benchmarks (Fig.~\ref{fig:teaser}a). Once top methods hit the ceiling, the
benchmark can no longer tell them apart, raising a deeper question: does a
100\% success rate mean the task is actually solved? The example in
Fig.~\ref{fig:teaser}c suggests not. That program passes every test instance of
a LIBERO-Plus~\cite{fei2025liberoplus} task, yet it always grasps the bowl on
the rim facing the robot base. Shifting the bowl closer to the wooden cabinet blocks the robot's wrist against
the cabinet, even though grasping the opposite rim succeeds. Building
harder benchmarks with more objects or longer horizons is one response, yet
coding agents are saturating those in
turn~\cite{huang2026kinder,robodojoLeaderboard2026}.

Harder \emph{passive} benchmarks keep saturating for a simple reason: no fixed set of
test instances can cover every valid physical configuration of a task. Different coding agents may pass the same fixed tests by overfitting to sampled instances of the
benchmark, exploiting different hidden physical assumptions that those
evaluation cases overlook.
Harder benchmarks and robustness suites~\cite{fei2025liberoplus,chen2026robodojo}
face the same limit, because their instances are still chosen before the program
exists. By contrast,
failures like the one in Fig.~\ref{fig:teaser}c depend on the specific program
under test, while other programs solve that instance. Instead, adapting test instances to each program directly targets its specific
hidden assumptions and continually generates new tests as the program changes.

\begin{figure*}[t]
  \centering
  \includegraphics[width=\textwidth]{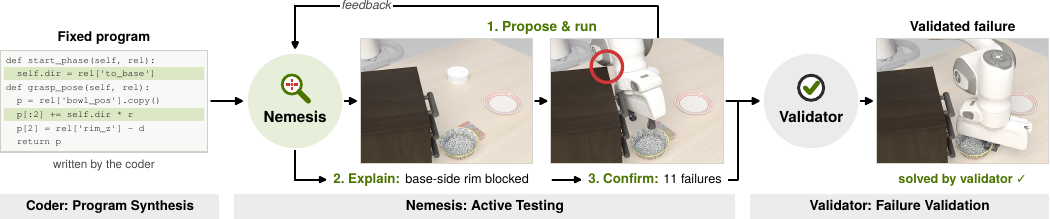}
  \caption{\textbf{Overview of RoboNemesis.} The nemesis
  (1) proposes an instance
  within the allowed ranges, on which the robot runs the fixed program, (2)
  explains the failure by a physical assumption of the program, and (3) confirms the
  explanation on further instances. The validator confirms solvability by
  grasping the opposite rim clear of the cabinet (and placing the bowl on the
  plate).}
  \label{fig:overview}
\end{figure*}

Coding agents make \emph{active} testing practical for robot programs. By watching
a program run or reading its code, an agent can quickly spot a rigid assumption
made by the program, such as always grasping the base-facing rim, and build a
valid instance where the program fails. We realize this idea through RoboNemesis
(Fig.~\ref{fig:overview}), an active testing system with coding agents in the loop.
To expose hidden assumptions of a fixed program, one coding agent reads its
code, runs it in simulation, and builds valid instances where the program fails.
This agent also names each violated physical assumption (e.g., free space beside
the bowl's base-facing rim) and confirms it on further instances; we call it the
\emph{nemesis}. To rule out
unsolvable instances, an independent solver validates every failing instance
with a solution; we call it the \emph{validator}. We say an attack
\emph{breaks} a program when it produces a validated failure. Since different programs break on different instances, RoboNemesis compares them
by how often and how quickly they break, groups failures by assumption, and
checks transfer.

Our central hypothesis is that, for agent-written robot programs, harder
passive benchmarks of the same task quickly re-saturate, whereas an active
benchmark adapting to each program more effectively overcomes saturation.
Specifically, overcoming saturation requires both separating tied programs and
continuing to provide useful feedback as they improve. Here, a passive benchmark means any set of
instances fixed before the program exists, such as larger random samples,
stronger perturbations, or failures from other programs.

Preliminary experiments across 32 LIBERO-Plus~\cite{fei2025liberoplus} and
KinDER~\cite{huang2026kinder} tasks, nine coding agents, and
three synthesis harnesses provide initial support for this hypothesis. First,
RoboNemesis breaks two thirds of programs achieving a 100\% success rate,
showing that saturation hides widespread failures. Second, a failing instance
breaks another program only 10\% of the time, showing that failures belong to
each program rather than the task and are missed by fixed sets. Third, failures
stem from a small set of recurring physical assumptions of the coding agent that
predict further failures, providing useful feedback. Fourth, even though each program is
evaluated on different instances, two nemesis models still separate and rank
coding agents and harnesses consistently. Finally, we lay out the full experimental
plan to further test our hypothesis. 

%% file: sections/2_related_work.tex

\section{Related Work}
\label{sec:related_work}

\noindent\textbf{Passive Benchmarks for Agentic Robotics.}
Coding agents writing robot policies as
programs~\cite{liang2022cap,merler2026agentic,liu2026rapid,lu2026aspire} are
evaluated by success rate on fixed test sets. Harder benchmarks and perturbation
suites such as LIBERO-Plus~\cite{fei2025liberoplus} and
RoboDojo~\cite{chen2026robodojo} raise difficulty, yet still fix test instances
before the program exists. Our central hypothesis challenges this passive
paradigm: because different programs overfit via different hidden assumptions,
harder fixed sets still re-saturate.

\noindent\textbf{Adversarial Evaluation in Robotics and Beyond.}
Robotics red-teaming tests out-of-distribution generalization via novel
instructions~\cite{karnik2024embodied}, visual shifts~\cite{sagar2024robomd}, or
unseen object shapes~\cite{goel2025geometric}, which does not answer whether a
100\% success rate solves the benchmark task itself. RoboNemesis instead probes
readable robot programs strictly within allowed parameter ranges, validates
solvability, and inspects code and rollouts to name violated physical
assumptions. Most closely related are interactive NLP
benchmarks~\cite{kiela2021dynabench}, whose robustness gains remain
debated~\cite{kaushik2021efficacy,wallace2022analyzing}. RoboNemesis tests this paradigm on robot programs, asking whether
active testing ranks tied programs and keeps giving useful
feedback.

%% file: sections/3_formulation.tex
\section{Problem Formulation}
\label{sec:formulation}

A robot task consists of a goal (e.g., the bowl rests on the plate), a time
limit, and a distribution $\rho$ over a set $\mathcal{X}$ of
instances~\cite{liu2023libero,merler2026agentic}. An \emph{instance} $x$ is an
initial state within the allowed parameter ranges specified by the benchmark
(such as valid object poses, counts, and initial robot states). A
\emph{policy} $\pi$ \emph{solves} $x$ if the robot reaches the goal from $x$
within the time limit. Here, the policy is a fixed robot program that reads
the object states. An instance is \emph{solvable} if some sequence of actions
reaches the goal within the time limit. A policy \emph{solves the task} if it
solves every solvable instance~\cite{silver2024generalized}. A \emph{failure}
is a solvable instance that the policy does not
solve~\cite{corso2021survey}, and the \emph{failure set} collects the failures
of a policy:
\begin{equation}
  \mathcal{F}_\pi=\{\,x\in\mathcal{X} : x \text{ is solvable and } \pi \text{ does not solve } x\,\}.
  \label{eq:failure_set}
\end{equation}

\noindent\textbf{Evaluation.} To evaluate a policy is to test whether it
solves the task and to compare it with other policies. A passive benchmark measures how often the
policy solves a finite set of instances sampled from $\rho$~\cite{merler2026agentic}. Because this finite set underspecifies the solvable instances in $\mathcal{X}$,
a 100\% success rate does not show that $\mathcal{F}_\pi$ is empty, i.e., that
the policy solves the task.

\noindent\textbf{Objective.} While the passive benchmark is increasingly
saturated, we instead evaluate a policy by its failures. An \emph{evaluator}
runs $\pi$ on at most $T$ instances. Its objective is to find \emph{validated
failures}: instances on which $\pi$ fails together with a solving action
sequence confirming $x\in\mathcal{F}_\pi$.

A benchmark is \emph{passive} if its instances (or generating distribution) are
fixed before the evaluated policies exist, and \emph{active} if its instances
depend on the policies under evaluation. RoboNemesis uses active testing because it constructs each evaluation instance after
inspecting $\pi$, and any cross-policy transfer pool is rebuilt from the
current policies whenever they change (once frozen, it becomes passive). From
validated failures we measure robustness, failure specificity, and the violated
physical assumptions of $\pi$.

%% file: sections/4_method.tex
\section{RoboNemesis}
\label{sec:method}

RoboNemesis tests our hypothesis by replacing a fixed test set with an
active testing system that adapts to the program under test. Because a finite passive
benchmark underspecifies the task, failures behind a 100\% success rate are rare
under $\rho$ and mostly program-specific. Rather than sampling fixed tests in
advance, RoboNemesis builds each test instance dynamically from the program's
code and behavior (Fig.~\ref{fig:overview}).

Each coding agent writes a robot program within a fixed budget (e.g., 2 hours
or \$20 in API cost). During synthesis, it can test its program, construct its
own test instances, and refine the code. We call this agent the \emph{coder};
once synthesis finishes, its program stays fixed.
RoboNemesis evaluates that program with two components. To expose failures left
untested by passive tests, a coding agent finds valid failing instances and
explains each (the \emph{nemesis}). To confirm solvability, a reference solver and fallback agent validate every
failure (the \emph{validator}).

\subsection{Nemesis}

The nemesis searches like a human tester: it reads the program's code, edits
task parameters, runs the fixed program in simulation, and inspects the
resulting trajectory and outcome. Within each
benchmark's allowed parameter ranges, it sets task parameters such as object counts,
poses, and positions to create new task instances. Using both code inspection
and rollout feedback, it forms hypotheses about what the program assumes and
tests them iteratively. Because a coding-agent search is stochastic, we evaluate each fixed program
across $R$ independent \emph{attack runs} (e.g., $R=5$). Within a single attack
run, the nemesis starts from a benchmark instance drawn from $\rho$ and repeats
three steps for up to $T$ instances (e.g., $T=60$):

\noindent\textbf{Propose.} As the first step, the nemesis proposes a new instance within the
allowed parameter ranges to target a suspected blind spot (e.g., shifting the bowl
beside the cabinet in Fig.~\ref{fig:overview}). A proposal is
accepted only if all parameters stay within the allowed ranges of the task, no objects overlap,
and the goal is not already satisfied. The fixed program then runs within the
time limit, keeping every failure inside the task specification.

\noindent\textbf{Explain.} When the program fails, the nemesis declares a
structured \emph{failure family} before testing further instances: it names the
violated \emph{physical assumption} (a condition taken for granted, e.g., free
space beside the bowl's rim), its trigger conditions, a falsifiable prediction, and supporting
code evidence. Whenever the nemesis declares another failure family in the same run, it must
state how the new assumption differs from earlier ones to avoid duplicates.

\noindent\textbf{Confirm.} To test whether the declared assumption predicts
further failures, the nemesis builds at least ten additional failing
instances violating it (e.g., eleven total in Fig.~\ref{fig:overview}),
with each supporting at most one family. Only failures passed by the validator count toward metrics and families. 

Across the $R$ attack runs of a program,
families with high lexical overlap in their names and triggers are merged into
distinct per-program \emph{assumptions}. For aggregate analysis, an independent LLM classifies confirmed families by
category.

\subsection{Validator}
The validator checks that each failing instance is genuinely solvable by the same
robot under the same dynamics and time limit. It first runs a \emph{reference
program} independent of the coder, such as a planner with full simulator access
or a published solver for the task. If the reference program fails, a separate
coding agent, the \emph{solver agent}, with the same black-box simulator and
object states as the coder, searches for an action sequence solving that single
instance. Any solving action sequence confirms solvability and turns the
instance into a validated failure; otherwise, it is discarded.

\subsection{Evaluation Metrics}
\label{sec:metrics}

To rank programs tied at a 100\% success rate and test whether failures are
shared or program-specific, RoboNemesis compares programs primarily by break
rate and budget to break, alongside a transfer test and failure families.

\noindent\textbf{Break Rate and Budget to Break.} We run $R$ independent attacks
on a fixed program $\pi$, each testing up to $T$ valid instances. Let $t_r(\pi)$
be the number of instances tested in run $r$ until the first validated failure
(or $\infty$ if none is found). The \emph{break rate} is the fraction of runs
that break $\pi$, and the \emph{budget to break} is the average number of
instances tested up to the first failure (counted as $T$ if unbroken):
\begin{align}
  \mathrm{BreakRate}(\pi)&=\tfrac{1}{R}\textstyle\sum_{r=1}^{R}\mathbf{1}\,[\,t_r(\pi)\le T\,],
  \label{eq:break_rate}\\
  \mathrm{Budget}(\pi)&=\tfrac{1}{R}\textstyle\sum_{r=1}^{R}\min(t_r(\pi),\,T).
  \label{eq:budget}
\end{align}
For example, with $T=60$, breaking a program in 1 of 5 runs on instance 22
gives a 20\% break rate and 52.4 budget. Lower break rate and higher budget
reflect greater robustness, yet surviving never proves $\mathcal{F}_\pi=\emptyset$.

\noindent\textbf{Transfer Test.} Break rate evaluates each program on its own
tailored instances. To check whether failures are program-specific, we also test
one program's validated failures on other programs for the same task (by other
coders under the same harness, or by the same coder under another harness). Because some physical assumptions produce far more failing instances than others
across runs, pooling all failures directly would let a single easy-to-trigger
assumption dominate the transfer rate. To weight each distinct assumption equally, we sample one or two validated
failures $X_a$ per assumption $a$ of $\pi$ (re-checking that $\pi$ still fails)
and test another program $\pi'$ on $X_a$:
\begin{equation}
  \mathrm{Transfer}(a\to\pi')=\frac{1}{|X_a|}\sum_{x\in X_a}\mathbf{1}\,[\,\pi'\text{ fails on }x\,].
  \label{eq:transfer}
\end{equation}
Averaging across other programs gives how often $\pi$'s failures break others
(\emph{breaks others}), while testing $\pi$ on other programs' failures gives
how often others break $\pi$ (\emph{broken by others}). Low transfer shows that
failures are specific to each program. Because every program is evaluated on a
shared pool of others' failures without a nemesis, \emph{broken by others} also
cross-checks our break-rate rankings.

%% file: sections/5_experiments.tex
\section{Preliminary Experiments}
\label{sec:experiments}

\begin{table*}[t]
  \centering
  \caption{\textbf{Active testing of perfect-score programs} (Attacked: all
  programs; Perfect: 100\% success rate; Never broken: across $R=5$ runs;
  Break rate and Budget: Eqs.~\ref{eq:break_rate}--\ref{eq:budget}). \emph{vs.\
  same tasks}: break-rate difference in points against other coders'
  perfect-score programs on shared tasks (harness rows: other harnesses for the
  same coder and task; bold: 95\% CI excludes zero; --: too few programs or
  undefined). \emph{Transfer test} (Eq.~\ref{eq:transfer}): share of other
  coders' programs broken by or breaking each row (harness rows: same coder's
  other harnesses).}
  \label{tab:trend}\label{tab:writers}\label{tab:transfer}\label{tab:harness}
  \footnotesize
  \setlength{\tabcolsep}{3.4pt}
  \definecolor{opus}{HTML}{BED399}
  \definecolor{astra}{HTML}{C9C9C5}
  \definecolor{ratetrack}{HTML}{F1F2F0}
  \newcommand{\ratecell}[3][]{%
    \rlap{\color{ratetrack}\rule[-1.3pt]{29pt}{7.4pt}}%
    \rlap{\color{#2}\rule[-1.3pt]{\dimexpr29pt*#3/100\relax}{7.4pt}}%
    \makebox[29pt][r]{#1#3\%\hspace{1pt}}}
  \newcommand{\sharecell}[3][]{%
    \rlap{\color{ratetrack}\rule[-1.3pt]{36pt}{7.4pt}}%
    \rlap{\color{#2}\rule[-1.3pt]{\dimexpr36pt*#3/25\relax}{7.4pt}}%
    \makebox[36pt][r]{#1#3\%\hspace{1pt}}}
  \begin{tabular*}{\textwidth}{@{\extracolsep{\fill}}l rr rrr rr rr rr rr@{}}
    \toprule
     & \multicolumn{2}{c}{\textbf{Programs}}
     & \multicolumn{3}{c}{\textbf{Never broken by}}
     & \multicolumn{2}{c}{\textbf{Break rate}}
     & \multicolumn{2}{c}{\textbf{vs.\ same tasks}}
     & \multicolumn{2}{c}{\textbf{Budget to break}}
     & \multicolumn{2}{c}{\textbf{Transfer test}} \\
    \cmidrule(lr){2-3}\cmidrule(lr){4-6}\cmidrule(lr){7-8}\cmidrule(lr){9-10}\cmidrule(lr){11-12}\cmidrule(l){13-14}
    \textbf{Coder} & Attacked & Perfect & Opus & Astra & either & Opus & Astra & Opus & Astra & Opus & Astra & Breaks others & Broken by others \\
    \midrule
    GPT-6.2 Astra     & 96 & 89 & 42 & 37 & \textbf{33} & \ratecell{opus}{36} & \ratecell{astra}{38} & $\mathbf{-16}$ & $\mathbf{-19}$ & 47.1 & 45.1 & \sharecell[\bfseries]{opus}{20} & \sharecell{astra}{5} \\
    GPT-6.2 Sol       & 95 & 76 & 24 & 28 & \textbf{19} & \ratecell{opus}{40} & \ratecell{astra}{41} & $-8$ & $\mathbf{-10}$ & 46.6 & 44.3 & \sharecell[\bfseries]{opus}{22} & \sharecell{astra}{6} \\
    Claude Opus 5.5   & 96 & 66 & 23 & 21 & \textbf{17} & \ratecell{opus}{43} & \ratecell{astra}{47} & $-3$ & $-4$ & 43.0 & 42.8 & \sharecell{opus}{7}  & \sharecell{astra}{12} \\
    GPT-6 Astra       & 96 & 69 & 23 & 18 & \textbf{16} & \ratecell{opus}{47} & \ratecell{astra}{50} & $0$ & $-1$ & 41.5 & 40.2 & \sharecell{opus}{11} & \sharecell{astra}{10} \\
    GPT-6.1 Sol       & 96 & 68 & 22 & 17 & \textbf{15} & \ratecell{opus}{50} & \ratecell{astra}{59} & $+2$ & $\mathbf{+8}$ & 40.1 & 35.0 & \sharecell{opus}{13} & \sharecell{astra}{9} \\
    Claude Sonnet 5.5 & 95 & 55 & 11 & 11 &  \textbf{9} & \ratecell{opus}{59} & \ratecell{astra}{60} & $\mathbf{+16}$ & $\mathbf{+12}$ & 37.9 & 38.2 & \sharecell{opus}{6}  & \sharecell{astra}{18} \\
    Claude Haiku 5.5  & 72 & 19 &  7 &  8 &  \textbf{6} & \ratecell{opus}{49} & \ratecell{astra}{51} & $\mathbf{+19}$ & $+15$ & 38.3 & 36.8 & \sharecell{opus}{3}  & \sharecell{astra}{14} \\
    GPT-6.1 Terra     & 95 & 41 & 10 &  5 &  \textbf{5} & \ratecell{opus}{60} & \ratecell{astra}{74} & $\mathbf{+15}$ & $\mathbf{+25}$ & 35.8 & 30.1 & \sharecell{opus}{5}  & \sharecell[\bfseries]{astra}{20} \\
    GPT-6 Luna        & 53 &  7 &  4 &  4 &  \textbf{4} & \ratecell{opus}{34} & \ratecell{astra}{37} & -- & -- & 47.8 & 45.0 & \sharecell{opus}{0}  & \sharecell{astra}{18} \\
    All               & 794 & 490 & 166 & 149 & \textbf{124} & \ratecell{opus}{46} & \ratecell{astra}{50} & -- & -- & 42.4 & 40.2 & \sharecell{opus}{10} & \sharecell{astra}{10} \\
    \midrule
    \textbf{Harness} & & & & & & & & & & & & & \\
    RoboCode & 264 & 177 & 64 & 57 & \textbf{51} & \ratecell{opus}{41} & \ratecell{astra}{46} & $\mathbf{-11}$ & $\mathbf{-9}$ & 44.5 & 43.0 & \sharecell{opus}{17} & \sharecell{astra}{11} \\
    RAPID    & 265 & 169 & 68 & 59 & \textbf{47} & \ratecell{opus}{41} & \ratecell{astra}{44} & $\mathbf{-8}$ & $\mathbf{-8}$ & 45.1 & 42.6 & \sharecell{opus}{17} & \sharecell{astra}{7} \\
    ASPIRE   & 265 & 144 & 34 & 33 & \textbf{26} & \ratecell[\bfseries]{opus}{58} & \ratecell[\bfseries]{astra}{62} & $\mathbf{+22}$ & $\mathbf{+20}$ & 36.7 & 34.0 & \sharecell{opus}{7} & \sharecell[\bfseries]{astra}{23} \\
    \bottomrule
  \end{tabular*}
\end{table*}

\begin{figure}[t]
  \centering
  \includegraphics[width=\columnwidth]{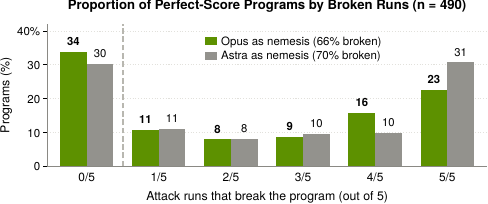}
  \caption{\textbf{Break-rate distribution of the 490 perfect-score programs.}
  Proportion of programs with 100\% success on passive tests broken in 0 to 5 of five
  attack runs under the Opus (green) and Astra (gray) nemeses. Two thirds
  (66\%) break in at least one Opus run, 70\% under Astra, and 75\% under
  either.}
  \label{fig:proxy}
\end{figure}
We conduct preliminary experiments in simulation to evaluate our central
hypothesis, examining whether failures persist behind a 100\% success rate,
whether they are program-specific and governed by recurring physical
assumptions, and whether active testing separates tied programs.

\subsection{Experiment Setup}
\label{sec:setup}

Our evaluation spans 32 saturated robotic tasks: 10 spatial manipulation tasks
from LIBERO-Plus~\cite{fei2025liberoplus} and 22 physical reasoning task
families from KinDER~\cite{huang2026kinder}. Because the evaluated programs read ground-truth
object states rather than images, we include only layout and initial
robot-state perturbations on LIBERO-Plus. We measure each program's benchmark
success rate on 100 unseen KinDER seeds~\cite{merler2026agentic} or on unseen
LIBERO-Plus seeds with stronger perturbations, calling a program
\emph{perfect-score} if it reaches 100\% success.

Nine coders each synthesize one program per task under three harnesses:
RoboCode~\cite{merler2026agentic} (free iterative coding), along with our
reimplementations of RAPID's relational program structure~\cite{liu2026rapid}
and ASPIRE's fixed-set candidate search~\cite{lu2026aspire} without their
prebuilt low-level libraries. Every coder receives the exact same task
parameter ranges as the nemesis and can freely build its own test instances
within those ranges during synthesis. Two independent nemeses, Claude Opus~5.5
(Opus) and GPT-6 Astra (Astra), attack every program achieving at least a
10\% benchmark success rate in $R=5$ independent runs of up to
$T=60$ valid instances. To validate solvability, the validator first
runs a reference solver (a full-geometry planner on LIBERO-Plus and RoboCode's
released program on KinDER~\cite{merler2026agentic}), backed by the solver
agent.

\subsection{Failures Persist Behind 100\% Success}
\label{sec:rq1}

Reaching a 100\% benchmark success rate rarely means a task is solved. Across
all perfect-score programs, the Opus nemesis breaks two thirds, and at least one
nemesis breaks three quarters (Fig.~\ref{fig:proxy}, Table~\ref{tab:trend}). On over a quarter of the tasks, not a single perfect-score program survives
untouched:
every one breaks on valid, solvable instances inside the allowed ranges, even
though coders received those exact ranges.

\begin{figure*}[t]
  \centering
  \includegraphics[width=\textwidth]{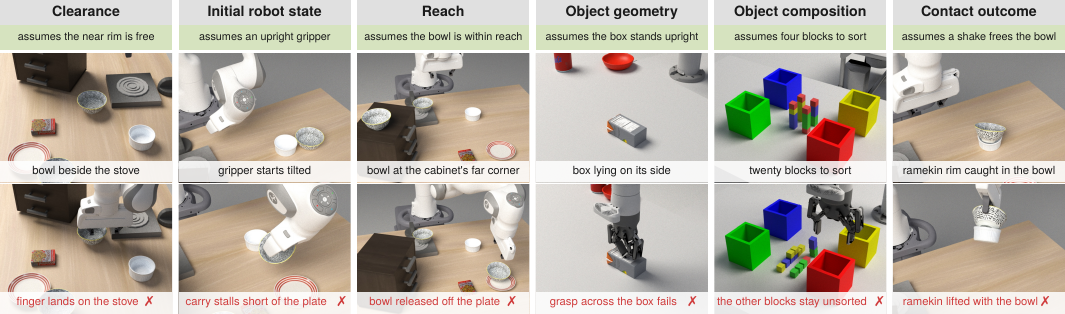}
  \caption{\textbf{Validated failures by violated assumption.} One validated
  failure per assumption category. \emph{Green:} what the program assumes. \emph{Top row:} the instance that the
  nemesis builds. \emph{Bottom row:} the failure of the program.}
  \label{fig:gallery}
\end{figure*}

\subsection{Failures Are Program-Specific}
\label{sec:rq2}

Cross-testing validated failures across programs shows that failures belong to
each program rather than the task. A failing instance rarely generalizes: it
breaks another coder's perfect-score program only 10\% of the time, and even
breaks a different program written by the same coder under another harness only
14\% of the time (Table~\ref{tab:transfer}). Low transfer is therefore not
merely a coder effect. Moreover, the small overlap that does occur mirrors
overall robustness: failures found on programs from the strongest coders
(GPT-6.2 Astra and GPT-6.2 Sol) are the most general and break other programs
most often, whereas their own programs rarely fail on others' failures.

This specificity directly challenges the idea of running RoboNemesis once,
freezing discovered failures into a harder passive benchmark, and stopping
adaptation. On tasks with cross-coder failures, pooling validated failures from other coders
breaks 46\% of perfect-score programs, whereas five active test runs break 70\%
of that subset. Even an adversarially built fixed set still misses many
program-specific failures.

\subsection{Failures Reflect Recurring Physical Assumptions}
\label{sec:rq3}

Rather than isolated edge cases, each program's failures organize around a small
set of underlying physical assumptions. Broken perfect-score programs fail
through only about four distinct failure families on average, sorting cleanly
into the six categories in Fig.~\ref{fig:gallery} ($\kappa=0.78$).

Crucially, these declared assumptions behave as predictive failure modes rather
than post-hoc descriptions. Once the nemesis identifies an assumption, the
program fails roughly four times more often on new instances targeting it
(jumping from 16\% to 65\%). Across independent attack runs, fresh searches rediscover the same assumption
27\% of the time on the same program versus 1.5\% on another program for the
same task, showing these capture real program flaws rather than nemesis bias. Notably, stronger coders do not
eliminate hidden assumptions; they shift them to a subtler level. Whereas weaker coders often rely on rigid hardcoded constants, such as a fixed
grasp pose, the most robust coders fail predominantly through simplified
geometric models, such as collision checks that omit a nearby obstacle or finger
margin.

\subsection{Active Testing Separates Tied Programs}
\label{sec:rq4}

Active testing fulfills the first requirement for overcoming saturation by
cleanly separating programs tied at 100\% success. Across shared tasks,
Table~\ref{tab:trend} reveals wide, consistent differences in break rate across
both coders and synthesis harnesses, with strong agreement between Opus and
Astra and matching trends in budget to break. Stronger coders such as GPT-6.2 Astra consistently write harder-to-break
programs than peers on shared tasks, whereas weaker coders' programs break far
more easily. Comparing harnesses for the same coder and task reveals another
key insight: optimizing candidates on fixed sets actively hurts robustness.
ASPIRE's fixed-set selection breaks 17 percentage points more often than
RoboCode and fails far more on transferred failures, while RAPID matches
RoboCode.

%% file: sections/6_plan.tex
\section{Planned Experiments}
\label{sec:plan}

\noindent\textbf{1) Program Improvement: Passive vs.\ Active Feedback.}
To test our central hypothesis directly, we ask whether active feedback helps
coders write more robust programs than passive benchmarks. Each coder iteratively improves its program under one
of three evaluation loops: the standard benchmark, a harder fixed set built
from other coders' validated failures, or live failures discovered with a
nemesis in the loop. We then evaluate the resulting programs with independent
testers: an unseen nemesis and 1{,}000 random
instances. Our hypothesis holds if improving against the harder fixed set yields little
gain over the baseline, whereas active feedback sharply cuts break rates and
keeps finding new failures.

\noindent\textbf{2) Equal-Cost Comparison and Ablations.}
To check whether adapting to a program's code is worth its cost, we measure how
many perfect-score programs each method breaks per test instance and per dollar
of API cost. First, we compare the nemesis against passive baselines: fixed
random sets, boundary sets, and the frozen pool of other coders' failures, to
test whether active search beats fixed sets at equal cost. Second, we compare
against non-LLM black-box search and a blind nemesis that cannot read source
code, isolating how much code inspection itself contributes. If any fixed set
matches the nemesis at equal cost, dynamic adaptation is unnecessary.

\noindent\textbf{3) Generalization Across Perception, Benchmarks, and
the Real World.} Our preliminary experiments evaluate state-based
programs in simulation on LIBERO-Plus and KinDER. To test how broadly
RoboNemesis generalizes, we will extend evaluation along two fronts. First, we
will evaluate vision-based programs with camera perception across LIBERO-Plus
visual perturbations (viewpoint, lighting, and textures) and additional
benchmarks such as Robosuite and RoboDojo, testing whether vision-based programs
similarly overfit through hidden physical and visual assumptions. Second, we
will move to real-world tabletop manipulation on a Franka Research~3 with camera
perception, where sensor noise, real contact dynamics, and costly physical
resets make large fixed test sets impractical. Using each program's named
assumptions to build targeted physical setups, we will test whether discovered failures
persist under real-world settings.

%% file: sections/7_conclusion.tex
\section{Conclusion}
\label{sec:conclusion}

As coding agents saturate passive benchmarks, a 100\% success rate no longer
proves a task solved or tied programs equally robust. RoboNemesis tests whether
active testing overcomes saturation more effectively than harder fixed sets. Our
preliminary results show that most perfect-score programs still break, failures
are program-specific and reflect recurring assumptions, and independent nemeses
rank coders consistently. Next, we will test iterative improvement, vision benchmarks,
and real robots to see if benchmarks need adaptive evaluators.